\documentclass{article}
\usepackage[main, final]{neurips_2026}

\usepackage[utf8]{inputenc} %
\usepackage[T1]{fontenc}    %
\usepackage{hyperref}       %
\usepackage{url}            %
\usepackage{booktabs}       %
\usepackage{amsfonts}       %
\usepackage{nicefrac}       %
\usepackage{microtype}      %
\usepackage{xcolor}         %
\usepackage{lipsum}
\usepackage{graphicx}
\usepackage{adjustbox}
\usepackage{multicol}
\usepackage{multirow}
\usepackage{amsmath}
\usepackage{amssymb}
\usepackage{colortbl}
\usepackage{xspace}
\usepackage{mathrsfs}
\usepackage{comment}
\usepackage{algorithm}
\usepackage{algorithmic}
\usepackage{makecell}
\usepackage{wrapfig}
\usepackage[most]{tcolorbox}    %
\usepackage{fancyvrb}            %
\usepackage{float}               
\usepackage{soul}
\usepackage{layouts}
\usepackage{pifont}
\usepackage{needspace}
\usepackage{afterpage}

\newcommand{\eg}{\textit{e.g.}}
\newcommand{\crs}{\ensuremath{\times}}
\newcommand{\chk}{\ensuremath{\checkmark}}

\title{SitCom: Scaling Egocentric Multi-Party Spoken Dialogue for Situated Communication Assistance}

\author{%
  \parbox[t]{\dimexpr\textwidth-2\tabcolsep\relax}{%
    \centering
    \mbox{Heeseung Yun\textsuperscript{2,1,*}}\quad
    \mbox{Sehun Lee\textsuperscript{1,3,*}}\quad
    \mbox{Sang Hoon Woo\textsuperscript{4,+}}\quad
    \mbox{Yoonji Nam\textsuperscript{1,+}}\quad
    \mbox{Sung-Feng Huang\textsuperscript{5}}\quad
    \mbox{Chao-Han Huck Yang\textsuperscript{5,\#}}\quad
    \mbox{Gunhee Kim\textsuperscript{1,\&}}\endgraf
    \vspace{3pt}
    \normalfont
    \mbox{\textsuperscript{1}Seoul National University}\quad
    \mbox{\textsuperscript{2}KAIST}\quad
    \mbox{\textsuperscript{3}KRAFTON}\quad
    \mbox{\textsuperscript{4}Georgia Tech}\quad
    \mbox{\textsuperscript{5}NVIDIA}\endgraf
    \vspace{3pt}
    \href{https://hs-yn.github.io/SitCom}{\texttt{https://hs-yn.github.io/SitCom}}%
  }
}

\begin{document}

\maketitle
\begin{NoHyper}
\renewcommand{\thefootnote}{}
\footnotetext{\textsuperscript{*}Co-first authors.\quad
  \textsuperscript{+}Equal technical contribution.\quad
  \textsuperscript{\#}Work done at NVIDIA.\quad
  \textsuperscript{\&}Corresponding author.}
\end{NoHyper}

\begin{figure}[h]
\centering
\includegraphics[width=0.99\textwidth]{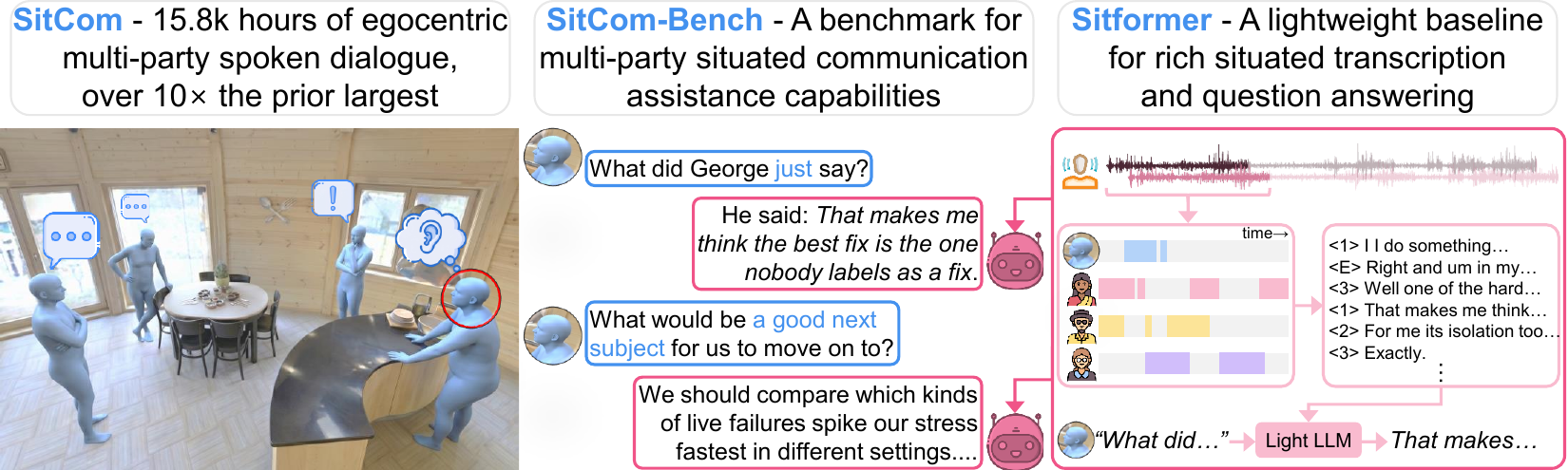}
\caption{
\textit{Imagine you are at a lively dinner and miss what a friend just said.}
We aim to enable situated communication assistance by means of a large-scale corpus \textbf{SitCom}, comprehensive benchmark \textbf{SitCom-Bench}, and assistant baseline \textbf{Sitformer}.
}
\label{fig:keyidea}
\end{figure}

\begin{abstract}
Multi-party spoken communication pervades daily life, yet even attentive participants routinely lose track of who said what, miss a turn, or struggle to recall something said minutes earlier.
As always-on wearables become commonplace, an assistant that listens alongside the user could ease this everyday friction.
We introduce \textit{Situated Communication Assistance}: on-demand support for users immersed in ongoing multi-party conversations, grounded in the same egocentric acoustic scenes they perceive.
We identify three core abilities in realizing this capability: producing a Rich Situated Transcription (RST) of \textit{who} said \textit{what}, \textit{when}, and \textit{where}; comprehending the conversation holistically; and answering user queries while the conversation is unfolding.
To address the persistent data scarcity in this regime, we build \textbf{SitCom}, a multi-party spoken dialogue corpus more than an order of magnitude larger than the largest prior multi-party corpus, pairing 15.8k hours of synthesized data with 144 hours of real recordings, standardized under a unified RST schema.
The synthesis pipeline generates group-structured scripts with persona-grounded speech and behaviors, and renders them in 3D scenes through a directional simulator with head-and-torso radiation.
Using this corpus, we construct \textbf{SitCom-Bench}, a fully human-validated question answering benchmark of 4.2k items spanning seven comprehension and four in-the-moment query subtypes.
Experiments show that combining synthetic and real data improves aggregate diarization and self-identification, and that in-the-moment querying remains hard even for frontier models, pointing to it as an open challenge distinct from post-hoc comprehension.
\end{abstract}

\section{Introduction}
\label{sec:intro}

Much of everyday spoken communication occurs in multi-person settings, \eg, family meals, conference receptions, group activities in a classroom or workplace, where several voices compete within a shared acoustic space and speakers often address different subsets of listeners.
In such environments, even attentive participants lose track of who said what to whom, miss a recent turn, struggle to follow a sub-conversation unfolding elsewhere in the room, or fail to remember a remark they only partially overheard minutes earlier.
These difficulties impose measurable cognitive load on normal-hearing listeners~\cite{pichora2016hearing,peelle2018listening},
and are most acute for those with hearing impairment.
As always-on wearables, such as smart glasses, earbuds, and hearing aids, become increasingly common~\cite{choudhury2021earable}, an assistant that quietly listens alongside the user could reduce this everyday friction~\cite{hu2025proactive,chen2025llamapie}.

Recent research has made meaningful progress along several fronts relevant to this field.
Full-duplex spoken dialogue language models~\cite{defossez2024moshi,nguyen2023dgslm,lin2025fdbench1} natively handle concurrent listener and speaker activity, but their single-floor formulation~\cite{edelsky1981floor} does not extend to the concurrent floors, addressee structure, and listener-relative geometry of group conversation.
Spatial audio-language models~\cite{zheng2024bat,chen2025savvy} reach scene-level reasoning at scale, yet on read speech or sound events rather than multi-party dialogue.
Real multi-party speech corpora preserve authentic group dynamics but are typically limited to hundreds of hours (Table~\ref{tab:dataset_comparison}); no existing corpus offers both scale and authentic group dynamics.
Developing assistants that operate within human conversations requires addressing these limitations.

In developing such assistants, we introduce \textit{Situated Communication Assistance}: on-demand support to a user participating in a multi-party spoken conversation, grounded in the same environment the user perceives.
To do so, the assistant must first perceive the conversation, generating Rich Situated Transcription (RST), a structured record of \textit{who} said \textit{what}, \textit{when}, and \textit{where} that underpins downstream comprehension.
Based on this record, the assistant should answer questions about the conversation by retrieving and reasoning over its content.
The most demanding capability, and our central open challenge, is addressing in-the-moment user queries: responding as conversations unfold, with incomplete context, and the right answer depends not only on \textit{what} is asked, but also on \textit{when}.
Together, these three capabilities, namely perception, comprehension, and in-the-moment response, define the scope of this work.

To fuel these capabilities despite the scarcity of real-world data, we build \textbf{SitCom}, an egocentric multi-party spoken dialogue corpus more than an order of magnitude larger than the largest prior multi-party corpus (Table~\ref{tab:dataset_comparison}). SitCom comprises both synthetic and real-world components.
The synthetic component, 15.8k hours produced by our pipeline, addresses the two distinctive demands of synthesizing group conversation: (i) an authoring stack that organizes each conversation into sequential stages with parallel sub-conversations, persona-grounded voicing, and prosody-aware listener behavior; and (ii) a directional simulator that places participants in a 3D scene and reproduces how speech actually propagates from each person's head and body.
To address the sim-to-real gap, the real component re-curates 144 hours from real corpora~\cite{kraaij2005ami,northcutt2020egocom,donley2021easycom} into a unified RST schema.

To assess comprehension and in-the-moment querying, we curate \textbf{SitCom-Bench}, a fully human-validated benchmark of 4.2k items.
General comprehension is evaluated through multiple-choice questions across seven retrieval and reasoning categories, refined with an adversarial loop in which a blind judge attempts to answer from question text alone; items the judge solves are dropped or rewritten to reduce textual shortcuts.
In-the-moment querying uses four template-driven subtypes (identity, utterance recall, summarization, and prospective inference) anchored to specific moments within the conversation, so the same template yields different gold answers at different moments, preventing shortcuts based on question phrasing alone.
All questions are verified by multiple annotators to filter out incorrect or ambiguous pairs.

We build a baseline 
named \textbf{Sitformer}, whose perceiver produces RST from binaural inputs, which a lightweight LLM responder consumes to answer.
Probing RST and SitCom-Bench with a variety of models, %
three observations stand out.
First, combining real and synthetic data yields the strongest aggregate diarization and self-identification performance among the training-source configurations. %
Second, on SitCom-Bench, in-the-moment queries are challenging even for frontier proprietary audio-LLMs, and our compact baseline achieves comparable performance.
Third, using oracle RSTs with the responder closes much of the gap to frontier models on general comprehension, but yields little change on in-the-moment querying, suggesting the latter is an open challenge that cannot be solved through better perception alone.

\begin{table*}[t!]
\caption{
Comparison of diverse spoken dialogue corpora.
Datasets with $^*$ are not publicly available.
($^\ddagger$ NOTSOFAR-1 augments these 299 recorded hours with 1k hours of ATF-based synthesis.)
}
\vspace{5pt}
\label{tab:dataset_comparison}
\centering
\begin{adjustbox}{width=\linewidth}
\begin{tabular}{lcccccccc}
\toprule
\hspace{130pt} & Situated & Egocentric & Full-duplex & Source & Topic & Speakers & Floors & Hours \\
\midrule
SWITCHBOARD~\cite{godfrey1992switchboard}  & \crs & \crs & \chk & Recorded & General & 2 & Single & 260$^*$ \\ 
Fisher~\cite{cieri2004fisher}              & \crs & \crs & \chk & Recorded & General & 2 & Single & 2000$^*$ \\
DailyTalk~\cite{lee2023dailytalk}          & \crs & \crs & \crs & Recorded & General & 2 & Single & 20 \\
CANDOR~\cite{reece2023candor}              & \crs & \crs & \chk & Recorded & General & 2 & Single & 850 \\
StyleTalk~\cite{lin2024styletalk}          & \crs & \crs & \crs & Synthetic & General & 2 & Single & 7 \\
Behavior-SD~\cite{lee2025behaviorsd}       & \crs & \crs & \chk & Synthetic & General & 2 & Single & 2,164 \\
Canal9~\cite{vinciarelli2009canal9}        & \chk & \crs & \chk & Recorded & Debate & 3-5 & Single & 43$^*$ \\
IDIAP Wolf~\cite{hung2010idiap}            & \chk & \crs & \chk & Recorded & Game & 8-12 & Single & 7 \\
MELD~\cite{poria2019meld}                  & \chk & \crs & \chk & Recorded & TV Script & 2-4 & Single & 14 \\
NOTSOFAR-1~\cite{vinnikov2024notsofar}     & \chk & \crs & \chk & Recorded & Meeting & 4-8 & Multi & 299$^\ddagger$ \\
AMI~\cite{kraaij2005ami}                   & \chk & \crs & \chk & Recorded & Meeting & 2-4 & Multi & 100 \\
EasyCom~\cite{donley2021easycom}           & \chk & \chk & \chk & Recorded & Restaurant & 3-6 & Multi & 5 \\
EgoCom~\cite{northcutt2020egocom}          & \chk & \chk & \chk & Recorded & General & 2-3 & Single & 39 \\ \hline
SitCom$_\text{Syn}$                        & \chk & \chk & \chk & Synthetic & General & 2-4 & Multi & 15,816 \\
SitCom$_\text{Real}$                       & \chk & \chk & \chk & Recorded & General & 2-6 & Multi & 144 \\
\textbf{SitCom}                            & \chk & \chk & \chk & Syn+Rec & General & 2-6 & Multi & 15,960 \\
\bottomrule
\end{tabular}
\end{adjustbox}
\vspace{-12pt}
\end{table*}

\section{Related Work}
\label{sec:relatedwork}

\textbf{Text-based multi-party conversations.}
Multi-party dialogue research has its roots in text, where Ubuntu IRC corpora established next-utterance and addressee prediction and thread disentanglement as defining tasks~\cite{lowe2015ubuntu, ouchi2016addressee,kummerfeld2019large}, later broadened by question-answering benchmarks over meetings, TV scripts, and asynchronous chat~\cite{yang2019friendsqa,li2020molweni,wu2022qaconv,prasad2023meetingqa}.
Graph- and discourse-aware models captured the reply structure and turn-taking dynamics that separate many-speaker exchanges from dyads~\cite{hu2019gsn, gu2021mpcbert, gu2022hetermpc, li2023em}.
Subsequent evaluations of LLMs on these benchmarks find that they handle local content but struggle with the structural reasoning across speakers, addressees, and threads that multi-party data demands~\cite{tan2023chatgpt, penzo2024llms}, and even purpose-built group-chat assistants remain text-mediated~\cite{mao2024muca}.
Yet such work serializes the conversation into a stream of speaker-labeled utterances~\cite{gu2022says}, abstracting away the concurrent floors~\cite{aoki2006party}, overlapping speech, prosody, and listener-relative direction that constitute real multi-party interaction and that an assistant operating inside a live conversation must contend with.

\textbf{Full-duplex spoken dialogue.}
Comprehending dialogue from speech rather than text began with spoken question answering over read monologue~\cite{lee2018spokensquad,lee2018odsqa}, and grew through half-duplex spoken language models that established modality-bridging recipes for audio-grounded chat~\cite{zhang2023speechgpt,chu2024qwen2audio,tang2024salmonn,fang2025llamaomni}.
Full-duplex spoken dialogue language models now natively handle concurrent listener and speaker activity~\cite{nguyen2023dgslm,defossez2024moshi,chen2025orise,yu2025salmonnomni}, supported by dialogue synthesis frameworks~\cite{lee2025behaviorsd,qian2025covomix2} and benchmarks probing turn-taking, backchanneling, and barge-in~\cite{lin2025fdbench1,lin2026fdbench15,arora2025talkingturns}.
This framing, however, is dyadic: two parties holding a single conversational floor~\cite{sacks1974simplest}.
The dyadic formulation has been productive within its scope, but does not trivially extend to group conversation, which introduces concurrent floors, addressee structure, and listener-relative geometry~\cite{edelsky1981floor}. %

A handful of recent efforts extend speech-side dialogue toward multi-party regimes.
Benchmarks for multi-speaker spoken language understanding~\cite{wang2025msubench,kwon2026m3slu} probe these settings, though they operate on monaural audio, leaving the listener-relative geometry and acoustic environment of group conversation outside their measurement scope.
The closest work by Xie \textit{et al.}~\cite{xie2025thinking} addresses directional speech recognition for egocentric audio with up to two concurrent speakers and shows that smart-glass-style arrays can support direction-aware transcription.
Our setting builds on this premise but extends it on two fronts: it is grounded in fully situated acoustic scenes that pair listener-relative geometry with realistic room and ambient acoustics~\cite{chen2022soundspaces2}, and it targets the assistant-level capability of helping a user comprehend the unfolding conversation, with RST as a foundational component (\S\ref{sec:statement}).

\textbf{Spatial audio for user and scene understanding.}
Beyond text and dyadic speech, a parallel line of work tackles audio comprehension where geometry and source layout matter.
Spatial audio-language models~\cite{zheng2024bat,devnani2024elsa} extend audio-LLMs with binaural or ambisonic encoders that jointly perform sound classification, source localization, and spatial reasoning, and a speech-side analogue takes multichannel input for direction-aware understanding~\cite{tang2024canllm}. %
The closest neighbor to our setting, SAVVY~\cite{chen2025savvy}, performs spatial QA over egocentric audio-visual captures, but treats the scene as a 3D dynamic-source map rather than an unfolding multi-party conversation.
A complementary thread studies wearer-centric perception from egocentric audio, 
including active speaker localization around the wearer~\cite{jiang2022egocentric},
auditory attention prediction over conversation partners~\cite{ryan2023egocentric},
and head-orientation-aware multisensory scene representations~\cite{yun2024swl,chowdhury2025egoadapt}.
Together these threads grow fluent at scene- and perception-level reasoning, %
but their output remains a localized event or a 360$^\circ$ heatmap, one step short of comprehending the conversation those events constitute.
A structural reason underlies this gap: data.
The spatial audio-language thread is fueled by spatializing existing audio at scale~\cite{sarabia2023spatiallibri,devnani2024elsa} or simulating non-speech sources in 3D scenes~\cite{zheng2024bat}, where the source content is read speech or sound events rather than multi-party dialogue.
Real conversational corpora that capture the multi-party regime, including egocentric ones~\cite{donley2021easycom,northcutt2020egocom,grauman2022ego4d,vzmolikova2024chime8} and far-field meeting recordings~\cite{kraaij2005ami,vinnikov2024notsofar}, preserve group dynamics but individually cap near 300 hours (Table~\ref{tab:dataset_comparison}).
The egocentric multi-party regime thus lacks a corpus that is both at scale and conversational. %

\section{Defining Situated Communication Assistance}
\label{sec:statement}

Before turning to how we close this data gap (\S\ref{sec:synthesis}),
we concretize \textit{Situated Communication Assistance} by scoping its inputs, properties, and the capabilities it must support.
The assistant takes the user's 2-channel binaural audio stream as input, continuously tracks the unfolding spoken dialogue without participating in it, and responds to the user without interrupting the conversation, with reasonable latency.
Since the dialogue is \textit{situated}, it should be grounded in environmental and spatial context, \eg, the acoustic properties of the room, the relative positions of speakers, and the ambient soundscape.
It should also be \textit{egocentric}, operating from a single user's perspective, capturing what that listener hears rather than an omniscient overhead recording.
We outline three core capabilities as follows: %

\textbf{(1) Rich Situated Transcription (RST).}
The foundation of situated communication assistance is a structured record of the unfolding conversation.
Standard rich transcription captures who spoke \textit{what} \textit{when}, produced by speaker diarization~\cite{park2022review,bredin2023pyannote,park2025sortformer}, automatic speech recognition~\cite{hinton2012deep,gulati2020conformer,radford2023robust}, or their joint formulation~\cite{fiscus2006rich,shafey2019joint}.
Our setting calls for two further elaborations: (i) self-identification and (ii) direction.
First, egocentric capture makes the wearer an asymmetric participant: their voice reaches the device with distinct propagation, and the assistant operates on their behalf,
motivating own-voice detection~\cite{lopez2019keyword,jiang2022egocentric}.
Moreover, in a situated scene, the listener-relative direction of each voice disentangles concurrent floors and is the primary cue human listeners rely on~\cite{bronkhorst1988effect,bronkhorst2015cocktail}, calling for direction-of-arrival estimation~\cite{chakrabarty2019multi,he2021neural}, whether consumed as direct conditioning or as an internal disambiguation signal.
We refer to the holistic output, \textit{i.e.}, \textit{who} spoke \textit{what}, \textit{when}, and \textit{where}, as RST.

\textbf{(2) General conversation comprehension.}
Beyond producing a faithful record, the assistant must support multifaceted comprehension of the conversation as a whole.
The user should be able to ask about it after the fact, much as one queries a long document.
Question answering offers the most direct lens, and we draw on question categories established in prior audio and speech QA benchmarks~\cite{yang2024airbench,sakshi2025mmau}, organized along two complementary axes.
\textit{Retrieval-oriented} questions seek information localized in the dialogue, such as the number of participants, a specific phrase that was uttered, or the moment a topic was first raised.
\textit{Reasoning-oriented} questions require composition across turns and speakers, \eg, causal relations between events, interpersonal relationships among participants, topic progression, and the evolution of subjects under discussion.

\textbf{(3) In-the-moment querying.}
The most distinctive demand on a situated communication assistant is to respond to the user while the conversation is still unfolding.
Conventional dialogue QA~\cite{li2020molweni,wu2022qaconv,prasad2023meetingqa} assumes the full conversation is available, but here the assistant has access only to what has been spoken up to the moment of the request.
Streaming QA has been explored in the video domain~\cite{yang2025svbench,lin2026streamingbench}, but in spoken dialogue, streaming has so far been confined to transcription (\eg, streaming ASR and diarization~\cite{medennikov2025streaming}); answering user queries on partial conversational context remains largely unaddressed.
We focus on common requests a user is likely to issue at low friction: who uttered a particular statement (\textit{identity}), what a given speaker (including the wearer) said earlier (\textit{utterance recall}), a brief recap of the conversation so far (\textit{summarization}), and plausible next utterances or topics, given how the conversation has developed (\textit{prospective inference}).
Together with the preceding capabilities, they operationalize an assistant that listens with the user, not only after the fact.

\section{Building SitCom}
\label{sec:synthesis}

\begin{figure}[t]
\centering
\includegraphics[width=\textwidth]{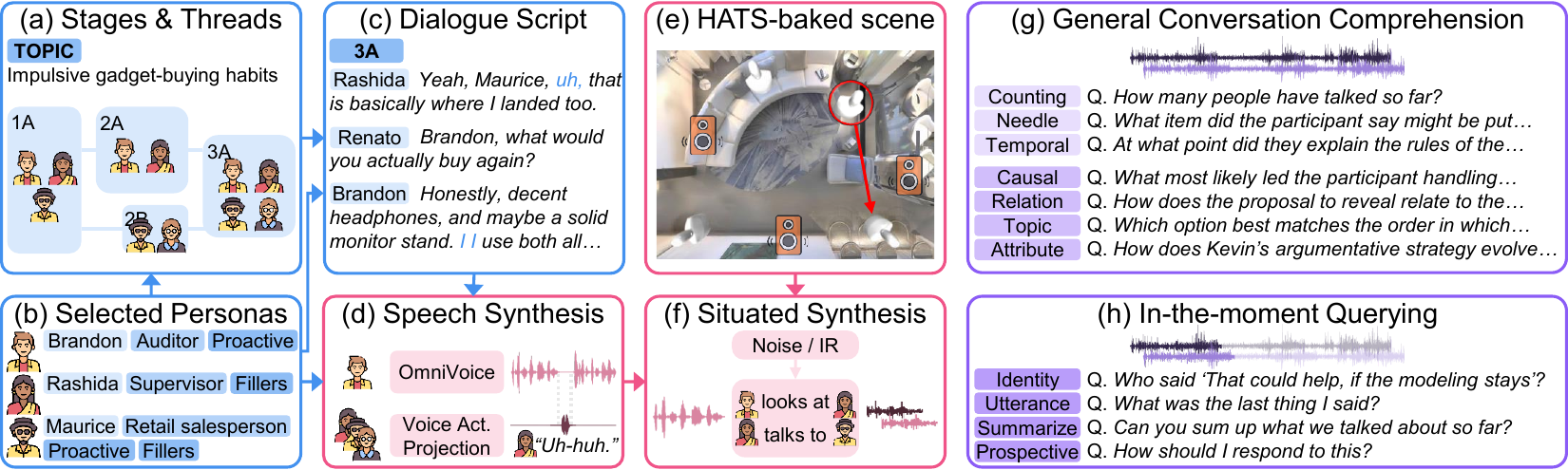}
\vspace{-15pt}
\caption{
(a-f) Overview of our SitCom synthesis pipeline, and (g-h) examples from SitCom-Bench.
}
\vspace{-6pt}
\label{fig:sitcom}
\end{figure}

\subsection{Multi-party Spoken Dialogue Generation}
\label{subsec:mpsd}

Producing realistic multi-party spoken dialogue at scale is the central bottleneck for situated communication assistance. 
As Table~\ref{tab:dataset_comparison} shows, every existing recorded multi-party corpus remains capped in the hundreds-of-hours range.
Behavior-SD~\cite{lee2025behaviorsd} demonstrates that synthesis can scale dyadic dialogue to thousands of hours while controlling behavioral traits, but moving beyond two speakers is not a matter of incrementing $N$: it requires rethinking conversation as a group artifact rather than a back-and-forth exchange.
We accordingly design the pipeline along three axes that scale nontrivially beyond dyadic synthesis: (i) group-level structure, (ii) persona-grounded authoring, and (iii) acoustically grounded listener behavior.
Concretely, the pipeline operates in two phases: an LLM authors a structured conversation script (i--ii), which is then rendered into audio with prosody-grounded listener responses (ii--iii).
All implementation details for \S\ref{sec:synthesis} are deferred to the Appendix.

\textbf{Stages and parallel threads.} 
Multi-party conversations are not flat sequences of turns; participants form transient sub-conversations that converge, split, and re-form as topics shift~\cite{egbert1997schisming}. 
We model this with a two-level decomposition: each conversation comprises at most four sequential \textit{stages}, and within each stage the speakers partition into one or more parallel \textit{threads}, each carrying its own SODA-style narrative~\cite{kim2023soda} and 10--15 utterances. 
A cross-stage memory carries earlier narratives forward so later stages remain coherent rather than drifting into independent monologues. 
Within each thread, the LLM controls a turn-taking order that forbids consecutive turns from the same speaker and biases proactive personas to take the floor more often~\cite{sacks1974simplest}. %
We cap at four speakers per conversation, which is in line with the single-floor ceiling reported in group conversation studies~\cite{dunbar1995size}. %

\textbf{Persona-grounded authoring.} 
Each speaker carries two complementary identities: a contextual one and a vocal one.
Their \textit{contextual identity}, \eg, an age, an occupation, and a free-text professional description, is sampled from Nemotron-Personas~\cite{meyer2025nemotronpersonas}, and the conversation topic is generated \textit{from} the sampled personas, so a topic naturally engages the participants' actual jobs and stated interests instead of defaulting to generic templates such as ``weekend plans.''
Their \textit{voice identity} is cloned per conversation using 1,016 reference voices across the corpus, combining OtoSpeech-FD~\cite{otoearth2025otospeech} for naturalness and LibriTTS~\cite{zen2019libritts} for timbral diversity: an order of magnitude larger than the voice inventory used in prior dyadic synthesis~\cite{lee2025behaviorsd}. %
Beyond identity grounding, utterance-level realism is enforced at LLM time through dynamic utterance-length control that prevents monotonous cadence, a dialogue-act inventory~\cite{strauss2010proactive} shaping turn intent, and disfluencies like fillers, repetitions, and self-corrections.
The script is then rendered by OmniVoice~\cite{zhu2026omnivoice} with hallucination guards to ensure clean per-utterance audio.

\textbf{Acoustically grounded listener behavior.}
Backchannels are placed not at the script level but on top of the rendered audio. 
A Voice Activity Projection model~\cite{inoue2024maai,inoue2025maaibackchannel} runs at 10\,Hz over each main utterance's synthesized waveform and emits a per-frame backchannel-opportunity score that reflects the prosody of that waveform.
Candidates above a threshold are accepted by a per-listener decision modulated by each persona's backchannel-frequency trait and the turn-taking context, with single-winner selection preventing simultaneous responses from multiple listeners.

\afterpage{%
\begin{table}[t]
\centering
\caption{Dialogue diversity across corpora. Higher is better for all measures.}
\label{tab:diversity}
\setlength{\tabcolsep}{2pt}
\begin{adjustbox}{width=\textwidth}
\begin{tabular}{@{}lcccccccc@{}}
\toprule
\multirow{2}{*}{Corpus} \hspace{60pt} & \multirow{2}{*}{AMI} & \multirow{2}{*}{EgoCom} & \multirow{2}{*}{EasyCom} & \multirow{2}{*}{MELD} & \multirow{2}{*}{Behavior-SD} & \multirow{2}{*}{SitCom} & \multicolumn{2}{c}{SitCom (test)} \\
\cmidrule(lr){8-9}
\noalign{\vskip -2pt}
& & & & & & & {\footnotesize no persona} & {\footnotesize ours} \\[-3pt]
\midrule
Lexical~\cite{mccarthy2010mtld} & 42.1 & 40.5 & 48.8 & 54.4 & 91.8 & \textbf{149.1} & 129.7 & \textbf{149.7} \\
Semantic~\cite{reimers2019sentence,tevet2021evaluating} & 0.453 & 0.580 & 0.648 & 0.767 & 0.645 & \textbf{0.789} & 0.370 & \textbf{0.797} \\
Topic~\cite{iab2024contenttaxonomy,ding2023enhancing} & 3.0 & 7.2 & 8.7 & 6.9 & 12.9 & \textbf{14.5} & 1.7 & \textbf{14.8} \\
\bottomrule
\vspace{-10pt}
\end{tabular}
\end{adjustbox}
\end{table}
}

\textbf{Dialogue diversity analysis.}
We analyze the diversity of our synthetic corpus with three measures in Table~\ref{tab:diversity}.
For lexical diversity, we use MTLD~\cite{mccarthy2010mtld}, a length-robust measure capturing vocabulary richness.
We compute mean pairwise cosine distance between text embeddings~\cite{reimers2019sentence,tevet2021evaluating} to capture semantic diversity.
Lastly, we measure topic diversity~\cite{ding2023enhancing} using the effective number of topics, \textit{i.e.}, the order-1 Hill number, over IAB categories~\cite{iab2024contenttaxonomy}, with our synthetic data leading on all three axes.

We conducted the ablation at the script level: we removed persona selection and grounding (Fig.~\ref{fig:sitcom}-(b)) and let the same LLM generate each conversation's topic and flow unconditioned, then compared 150 ablated conversations against 150 SitCom test conversations.
Removing persona grounding collapses the corpus most severely at the topic level: the effective number of topics collapses below two. This limits the range of questions supported by SitCom-Bench's construction mechanisms, \eg, topic-progression questions, side-thread distractor mining, and the causal/relationship categories.

\subsection{Situated Dialogue Synthesis}
\label{subsec:simulation}

Turning a multi-party script into binaural egocentric audio requires rendering each listener's two ear signals through the room geometry, the participants' bodies and orientations, and the ambient soundscape.
We use Matterport3D~\cite{chang2017matterport3d} as the scene corpus and SoundSpaces 2.0~\cite{chen2022soundspaces2} (SS2.0) as the impulse response (IR) propagation backbone, following recent spatial audio and speech literature~\cite{zheng2024bat,li2025sonicsim}.
However, SS2.0 emits sound only from omnidirectional point sources.
Speech directivity and the spatial-temporal composition of the scene both matter for situated multi-party audio, and we extend SS2.0 along these two axes.

\textbf{Directional speech via mesh-baked HATS.}
Real speech radiates from a head-and-torso geometry: forward radiation dominates above $\sim$1\,kHz while low frequencies are roughly omnidirectional~\cite{leishman2021directivity}.
Since SS2.0 does \textit{not} support a directivity pattern attached to its sources, we instead place the directivity into the geometry itself: we construct a head-and-torso simulator (HATS) mesh following the ITU-T~P.58 standard~\cite{itu1996hats} and bake it into the scene mesh for each non-listener participant.
To mitigate a residual artifact, where ray tracers over-attribute low-frequency energy to acoustic shadowing instead of diffraction around the head, we blend the directional IR $h_d$ rendered through the HATS-baked scene with an omni IR $h_o$ rendered through the bare mesh:
\begin{equation}
\hat{H}(f) \;=\; W(f)\,g\,H_o(f) \;+\; \bigl(1-W(f)\bigr)\,H_d(f),
\quad
W(f) \;=\; \cos^{2}\!\Bigl(\tfrac{\pi}{2}\,\text{clip}_{[0,1]}\!\bigl(\tfrac{f-f_\mathrm{low}}{f_\mathrm{high}-f_\mathrm{low}}\bigr)\Bigr),
\label{eq:blend}
\end{equation}
where $H_o,H_d$ are the FFTs of $h_o,h_d$, %
and $g$ is a one-third-octave RMS gain match around the transition midpoint. %
In total, we use 392K distinct speech IRs across 90 scenes to cover the listener and speaker positions and orientations required by the conversation timelines.

\textbf{Spatial-temporal scene composition.}
Speakers are placed at precomputed scene anchors under two constraints: a pairwise distance range, and mutual visibility verified by differential depth rendering, \textit{i.e.}, checking whether each point is visible from the other in HATS-inserted depth images.
The acoustic environment is grounded as well:
ambient noise is drawn from TUT Acoustic Scenes~\cite{mesaros2016tutscene} and MUSAN~\cite{snyder2015musan}, rendered through omnidirectional loudspeakers placed in the scene.
On the temporal axis,
head rotation is realized as IR interpolation between discrete head-orientation steps, following~\cite{li2025sonicsim}, and 
inter- and intra-utterance pauses and overlaps are parametrized from conversation-analytic measurements~\cite{jefferson1989preliminary,campione2002large,heldner2010pauses,levinson2015timing}.

\begin{wraptable}{r}{0.45\textwidth}
\centering
\vspace{-18pt}
\caption{Directivity error against anechoic measurements over 5 seeds~\cite{leishman2021directivity}.}
\vspace{5pt}
\label{tab:analysis}
\begin{tabular}{@{}lcc@{}}
\toprule
Method & RMS$_\downarrow$ & FBR$_\downarrow$ \\
\midrule
SS2.0~\cite{chen2022soundspaces2} & 5.43$\pm$0.00 & 4.29$\pm$0.00 \\
HATS-only & 11.27$\pm$0.41 & 3.96$\pm$0.04 \\
Blended (Ours) & \textbf{4.31$\pm$0.09} & \textbf{3.67$\pm$0.02} \\
Real~\cite{leishman2021directivity} & ~1.6 & - \\
\bottomrule
\end{tabular}

\end{wraptable}

\textbf{Propagation realism.}
We verify that the rendered IRs physically approximate real-world directivity by implementing an anechoic chamber inside the simulator and comparing against the open balloon measurements of~\cite{leishman2021directivity} on two metrics: the band-averaged area-weighted RMS directivity deviation for overall plausibility (RMS, dB) and front-to-back ratio error for directional asymmetry (FBR, dB)~\cite{brandner2020pilot}.
As summarized in Table~\ref{tab:analysis}, SS2.0 alone (omnidirectional emission) achieves zero variance across seeds, confirming the chamber is faithfully implemented but its directivity is uniformly off.
HATS-only improves FBR but spikes RMS, because the ray tracer over-shadows the back hemisphere beyond what real diffraction produces.
Our proposed blending reconciles the two passes and yields the lowest error on both metrics, narrowing the RMS gap to the reference measurement.

\subsection{SitCom and SitCom-Bench}
\label{subset:sitcombench}

\textbf{SitCom$_\text{Syn}$ and SitCom$_\text{Real}$.}
The pipeline of \S\ref{subsec:mpsd}--\ref{subsec:simulation} produces SitCom$_\text{Syn}$, yielding 27,000 rendered conversations totaling 15,816 hours of egocentric multi-party spoken dialogue.
To our knowledge, this exceeds the largest existing multi-party speech corpus by more than an order of magnitude (Table~\ref{tab:dataset_comparison}).
To complement synthesis with real-world coverage, we re-curate AMI~\cite{kraaij2005ami}, EasyCom~\cite{donley2021easycom}, and EgoCom~\cite{northcutt2020egocom} into our RST schema, yielding 144 hours of SitCom$_\text{Real}$ by unifying timebases, deriving listener-relative directions, designating headset or close-talk channels, and assigning stages from topic-shift markers or fixed-length chunking.

\textbf{Benchmark curation.}
SitCom-Bench evaluates the two comprehension capabilities of \S\ref{sec:statement} through items whose gold answers are derived from transcripts but whose inputs are the raw binaural audio, so that an item's solvability depends on what an assistant actually hears.
For general conversation comprehension, items are generated MCQs spanning seven categories along the retrieval- (counting, needle, temporal grounding) and reasoning-oriented (causal, relationship, topic progression, attribute change) axes of \S\ref{sec:statement} (Fig.~\ref{fig:sitcom}-(g)).
We design distractors by drawing on adjacent or concurrent threads in the same conversation, producing options that remain locally coherent yet globally inconsistent. %

For in-the-moment querying, items use fixed templates anchored to the request moment, with gold answers derived from the source conversation, so that the same template instantiated at different moments yields different answers and models cannot exploit question phrasing.
We instantiate the four subtypes as follows: (i) \textit{identity} asks who uttered a referenced span or who else participates in the listener's current floor; (ii) \textit{utterance recall} retrieves the most recent utterance of a designated speaker, including the wearer; (iii) \textit{summarization} is anchored at stage mid- and end-points and covers either the listener's own floor or a parallel one; and (iv) \textit{prospective inference} pairs an LLM-detected gap moment with the ego participant's actual next utterance, or the next stage's scenario, as the gold answer, with distractors authored as plausible but counterfactual continuations.

\textbf{Human validation.}
All benchmark items are human-validated under a two-tier protocol.
Items with unambiguous gold references, \textit{i.e.}, identity, utterance recall, and the retrieval-oriented categories, are reviewed by three expert annotators, who flag mis-grounded references and discard items they cannot unanimously verify.
Items with subjectivity, including the reasoning-oriented categories, summarization, and prospective inference, are routed to a crowdsourcing pool with multiple annotators per item and retained only above a pre-registered agreement threshold.
Human review discarded 8\% of the initial items; following final curation, the benchmark contains 4,173 items.

\begin{wrapfigure}{r}{0.4\textwidth}
\vspace{-10pt}
\centering
\includegraphics[width=\linewidth]{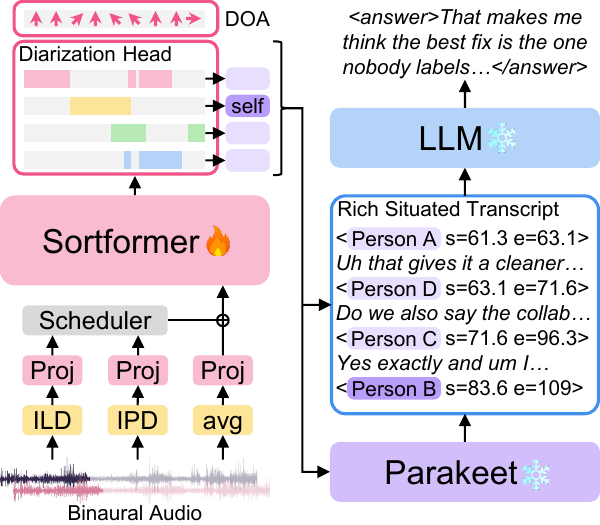}
\vspace{-13pt}
\caption{Our Sitformer architecture.}
\label{fig:baseline}
\vspace{-10pt}
\end{wrapfigure}

\section{Baseline Assistant for Situated Communication}
\label{sec:baseline}

Situated communication assistance imposes an asymmetric load on the assistant: perception runs ambiently while the conversation unfolds, whereas response generation is triggered only when the user issues a query.
This asymmetry motivates a \textit{perceive-then-respond} decomposition, in which a perception module continuously produces RST and a responder module consumes it on demand, as illustrated in Fig.~\ref{fig:baseline}.
The decomposition mirrors the capability structure of \S\ref{sec:statement} and exposes a diagnostic handle that end-to-end alternatives lack: substituting the produced RST with the ground-truth one isolates the contribution of upstream perception.

We build the perception module on Sortformer~\cite{park2025sortformer,medennikov2025streaming}, a chunk-streaming framework that supports concurrent multi-speaker activity, learning slot-to-speaker assignment via a combination of arrival-time-sorted (ATS) loss and a permutation-invariant loss (PIL).
We extend this backbone along three axes.
First, to inject binaural cues without disturbing the pretrained mel-domain encoder, we insert a binaural adaptor before the mel front-end.
The adaptor combines a mono pathway $(L+R)/2$ with auxiliary interaural level/phase difference pathways derived from the binaural STFT.
A step-conditioned linear schedule keeps the spatial pathways suppressed at initialization, so the backbone first operates in its pretrained regime and only gradually consumes the binaural cues as training progresses.
Second, since the wearer is acoustically and functionally asymmetric in egocentric capture and must be separable from other speakers downstream, we attach a lightweight self-prediction head over the per-slot speaker features.
Third, an 8-bin azimuth head per slot predicts speaker direction~\cite{hirvonen2015classification,hammer2021dynamically}.
We jointly train the model end-to-end with $\mathcal{L} = \mathcal{L}_{\text{ATS}} + \mathcal{L}_{\text{PIL}} + \lambda_{\text{self}}\,\mathcal{L}_{\text{self}} + \lambda_{\text{DOA}}\,\mathcal{L}_{\text{DOA}}$,
where $\mathcal{L}_{\text{ATS}}$, $\mathcal{L}_{\text{PIL}}$ are diarization BCE losses and the two auxiliary terms supervise self-prediction and azimuth classification.
For ASR, we apply multi-talker Parakeet~\cite{wang2025speaker} to the diarized segments off-the-shelf without fine-tuning.

The responder LLM takes the upstream RST and the user's query to produce an answer.
We render RST as a sequence of bracketed utterances of the form \texttt{<id=ego s=10.1 e=15.3>That makes me think...}, where \texttt{id} denotes a diarized slot (\texttt{ego}, \texttt{0}, \texttt{1}, …) and \texttt{s, e} are utterance start and end times in seconds.
Direction-of-arrival is omitted from this serialization: head rotation makes any text-level azimuth a noisy snapshot, %
and interlocutors typically stay in the wearer's frontal field so coarse direction adds little beyond diarization labels. %
Direction therefore enters the system only as a supervisory signal during perception training.
We utilize Qwen3.5-0.8B/4B~\cite{qwen35}, using its language pathway only.
The responder is evaluated zero-shot with no task-specific fine-tuning.

\section{Experiment}
\label{sec:experiment}

\begin{table*}[t!]
\caption{
Comparison of Rich Situated Transcription accuracy on the \textbf{SitCom} test split.
($^\dagger$ indicates the model failed to print parsable transcripts.)
}
\vspace{10pt}
\label{tab:rst}
\centering
\begin{adjustbox}{width=\linewidth}
\begin{tabular}{lcccccccccccc}
\toprule
\multirow{2}{*}{\makecell[l]{Methods}}
& \multicolumn{3}{c}{Spatial$_\downarrow$}
& \multicolumn{3}{c}{Self$_\uparrow$}
& \multicolumn{3}{c}{Diarization$_\downarrow$}
& \multicolumn{3}{c}{ASR$_\downarrow$} \\
\cmidrule(r{0.3em}){2-4} \cmidrule(r{0.3em}){5-7} \cmidrule(r{0.3em}){8-10} \cmidrule(r{0.3em}){11-13}
& S & R & All & S & R & All & S & R & All & S & R & All \\
\midrule
\multicolumn{13}{l}{(a) Comparison with rich transcription frameworks} \\ \midrule
Audio Flamingo Next~\cite{ghosh2026afnext}
    & - & - & - & - & - & - & - & - & - & -$^\dagger$ & -$^\dagger$ & -$^\dagger$ \\
VibeVoice-ASR~\cite{peng2026vibevoice}
    & - & - & - & - & - & - & - & - & - & 65.00 & 60.74 & 63.20 \\
pyannote~\cite{bredin2023pyannote} + \cite{wang2025speaker}
    & - & - & - & - & - & - & 49.56 & 50.40 & 49.91 & 62.17 & 59.35 & 60.98 \\
Sortformer~\cite{park2025sortformer} + \cite{wang2025speaker}
    & - & - & - & - & - & - & 39.65 & 53.45 & 45.46 & 56.70 & 58.55 & 57.48 \\
Streaming Sortformer~\cite{medennikov2025streaming} + \cite{wang2025speaker}
    & - & - & - & - & - & - & 38.50 & 51.74 & 44.08 & 56.80 & 58.29 & 57.43 \\
\textbf{Sitformer}
    & 45.46 & 23.39 & 39.32 & 93.81 & 72.20 & 84.57 & 15.89 & 37.91 & 25.17 & 61.68 & 59.76 & 60.87 \\
\midrule
\multicolumn{13}{l}{(b) Analysis on data configurations using \textit{mini-train} split} \\ \midrule
Sitformer (Mono audio)
    & - & - & - & 92.44 & 68.99 & 82.41 & 19.54 & 42.40 & 29.17 & 61.56 & 60.16 & 60.97 \\
Sitformer (Synthetic only)
    & 51.79 & 35.65 & 47.29 & 93.01 & 65.36 & 81.19 & 18.16 & 52.89 & 32.79 & 61.46 & 61.78 & 61.60 \\
Sitformer (Real only)
    & 49.11 & 33.87 & 44.87 & 80.88 & 64.88 & 74.03 & 29.88 & 39.63 & 33.99 & 57.37 & 59.91 & 58.44 \\
\textbf{Sitformer}
    & 51.83 & 32.76 & 46.52 & 91.71 & 68.78 & 81.90 & 19.05 & 42.74 & 29.04 & 61.75 & 60.67 & 61.30 \\
\bottomrule
\end{tabular}
\end{adjustbox}
\vspace{-15pt}
\end{table*}

\subsection{Rich Situated Transcription}
\label{subsec:rst}

\textbf{Evaluation protocol.}
We evaluate the perception module on a held-out test set spanning four domains, namely SitCom$_\text{Syn}$ and three real datasets (AMI, EgoCom, EasyCom), reporting performance on the synthetic split (S), the real split (R), and their union (All).
The four RST components are scored independently: direction-of-arrival by Earth Mover's Distance over the per-frame azimuth distribution (EMD, $^\circ$); self-prediction by F1 score (\%); overall speaker diarization by diarization error rate (DER, \%); and ASR by speaker-concatenated permutation-invariant word error rate (cpWER, \%) computed on per-speaker hypothesized transcripts.
We further ablate the audio input pathway (mono vs.\ binaural) and the training source (synthetic only, real only, combined) on a \textit{mini-train} subsample.

Since the egocentric binaural multi-party regime is not the native setting of any prior rich-transcription system, we compare against off-the-shelf pipelines to characterize how existing systems perform on this regime, rather than to claim direct head-to-head superiority.
Specifically, we evaluate two end-to-end audio-LLMs targeting transcription, Audio Flamingo Next~\cite{ghosh2026afnext} and VibeVoice-ASR~\cite{peng2026vibevoice}, and three diarization-then-ASR pipelines pairing pyannote~\cite{bredin2023pyannote}, Sortformer~\cite{park2025sortformer}, or its streaming variant~\cite{medennikov2025streaming} with multi-talker Parakeet~\cite{wang2025speaker}.
For an apples-to-apples reference point under matched data, the \textit{Mono audio} row in Table~\ref{tab:rst}-(b) corresponds to a Sortformer-style backbone trained on SitCom without our binaural adaptor, and can be read as a fine-tuned counterpart to the off-the-shelf systems above.

\textbf{Results and analysis.}
Off-the-shelf rich-transcription systems struggle in this egocentric multi-party regime.
Among diarization-capable baselines, DER stays in the 44--50\% range (Table~\ref{tab:rst}-(a)), while Sitformer reaches 25.17\% DER and additionally predicts direction-of-arrival (39.32$^\circ$ EMD) and self-identification (F1 84.57\%).
ASR is the one component where Sitformer does not lead: cpWER 60.87\% versus 57.43\% for Streaming Sortformer with Parakeet.

\begin{wraptable}{r}{0.44\textwidth}
\centering
\vspace{-7pt}
\caption{Performance by thread count on SitCom$_\text{Syn}$.}
\vspace{5pt}
\label{tab:sitcom-thread-breakdown}
\begin{adjustbox}{width=\linewidth}
\begin{tabular}{@{}lrrrr@{}}
\toprule
\multirow{2}{*}{Method}
& \multicolumn{2}{c}{Single-thread}
& \multicolumn{2}{c}{Multi-thread} \\
\cmidrule(lr){2-3}\cmidrule(lr){4-5}
& DER & cpWER & DER & cpWER \\
\midrule
\cite{bredin2023pyannote}+\cite{wang2025speaker}
& 31.53 & 38.92 & 55.71 & 69.57 \\
\cite{medennikov2025streaming}+\cite{wang2025speaker}
& 32.39 & 40.63 & 40.80 & \textbf{62.01} \\
Ours
& \textbf{10.92} & \textbf{38.76} & \textbf{17.63} & 69.18 \\
\bottomrule
\vspace{-15pt}
\end{tabular}
\end{adjustbox}
\end{wraptable}

Our analysis reveals that even a state-of-the-art multi-talker ASR still struggles in this regime. Table~\ref{tab:sitcom-thread-breakdown} localizes the difficulty to multi-thread dialogues, where Sitformer matches the best pipeline on single-thread cpWER (38.76 vs.\ 38.92) and leads DER by wide margins in both regimes (10.92 vs.\ 31.53 single-thread, 17.63 vs.\ 40.80 multi-thread). However, Sitformer trails on multi-thread cpWER (69.18 vs.\ 62.01), despite its substantially lower DER. What remains challenging is not multi-talker transcription per se, but sustained concurrent speech across parallel conversational floors with near/far-field dynamics.

Table~\ref{tab:rst}-(b) shows trade-offs across training sources: the combined source achieves the best aggregate DER and Self F1 among the three source configurations, while \textit{Real only} achieves the lowest aggregate spatial EMD and cpWER. %
The mono ablation keeps diarization competitive; spatial localization is not evaluated because DOA supervision is disabled.
Comparing the (a) and (b) Sitformer rows, the full training configuration improves DER by 3.87\,pp and spatial EMD by 7.20$^\circ$, while cpWER decreases from 61.30\% to 60.87\%.

\begin{table*}[t!]
\caption{
Comparison of model performance on the SitCom-Bench.
Sitformer (Oracle ASR) feeds ground-truth RST to the responder.
}
\vspace{10pt}
\label{tab:bench}
\centering
\begin{adjustbox}{width=\linewidth}
\begin{tabular}{lccccccccc}
\toprule
\multirow{2}{*}{\makecell[l]{Model}\hspace{80pt}} 
& \multirow{2}{*}{\#Params} 
& \multicolumn{3}{c}{General$_\uparrow$} 
& \multicolumn{5}{c}{In-the-moment$_\uparrow$} \\
\cmidrule(r{0.3em}){3-5} \cmidrule(r{0.3em}){6-10}
& & Retrieval & Reasoning & Total & Identity & Utterance & Summarize & Prospective & Total \\
\midrule
GPT-4o-Audio & -
    & 0.538 & 0.636 & 0.587 & 0.431 & 0.098 & 0.218 & 0.436 & 0.296 \\
Gemini 3 Flash & - 
    & 0.583 & 0.758 & 0.670 & 0.352 & 0.158 & 0.199 & 0.666 & 0.344 \\
Gemini 3.1 Pro & - 
    & 0.674 & 0.811 & 0.743 & 0.431 & 0.162 & 0.118 & 0.590 & 0.325 \\ \hline
LTU-AS~\cite{gong2023ltuas} & 7B
    & 0.122 & 0.201 & 0.161 & 0.113 & 0.042 & 0.056 & 0.219 & 0.108 \\
SALMONN~\cite{tang2024salmonn} & 13B
    & 0.248 & 0.286 & 0.267 & 0.229 & 0.080 & 0.078 & 0.321 & 0.177 \\
Qwen2-Audio~\cite{chu2024qwen2audio} & 8.4B
    & 0.315 & 0.228 & 0.272 & 0.216 & 0.142 & 0.093 & 0.397 & 0.212 \\
Audio Flamingo 3~\cite{ghosh2025af3} & 7B
    & 0.435 & 0.295 & 0.365 & 0.211 & 0.068 & 0.102 & 0.530 & 0.228 \\
Audio Flamingo Next~\cite{ghosh2026afnext} & 7B
    & 0.445 & 0.418 & 0.431 & 0.234 & 0.114 & 0.161 & 0.538 & 0.262 \\
Qwen3-Omni~\cite{xu2025qwen3omni} & 30B
    & 0.466 & 0.467 & 0.466 & 0.431 & 0.211 & 0.220 & 0.535 & 0.349 \\ \hline
Sitformer & 0.8B %
    & 0.403 & 0.210 & 0.306 & 0.296 & 0.152 & 0.185 & 0.413 & 0.261 \\
Sitformer & 4B %
    & 0.491 & 0.442 & 0.466 & 0.395 & 0.183 & 0.193 & 0.601 & 0.343 \\
Sitformer (Oracle Diarization) & 4B
    & 0.588 & 0.432 & 0.510 & 0.399 & 0.148 & 0.193 & 0.624 & 0.341 \\
Sitformer (Oracle ASR) & 4B
    & 0.760 & 0.585 & 0.673 & 0.199 & 0.323 & 0.226 & 0.637 & 0.346 \\
\bottomrule
\end{tabular}
\end{adjustbox}
\vspace{-10pt}
\end{table*}

\subsection{SitCom-Bench}
\label{subsec:sitcombench}

\textbf{Evaluation protocol.}
SitCom-Bench is evaluated per-category and aggregated under each capability.
Multiple-choice categories, \textit{i.e.}, retrieval, reasoning, in-the-moment identity, and prospective inference, are scored by accuracy.
For utterance recall we report BLEU-1, as this task is structurally retrieval-and-reproduce, where errors predominantly stem from misidentifying which past utterance to recall rather than from transcription mistakes (\textit{e.g.}, WER).
Summarization is scored with ROUGE-L.
General conversation comprehension and in-the-moment querying scores in Table~\ref{tab:bench} are obtained by averaging across their constituent categories, since all metrics are normalized to $[0,1]$.

We compare against two families.
The closed-source family consists of GPT-4o-Audio, Gemini 3 Flash, and Gemini 3.1 Pro, called through their audio APIs in zero-shot.
The open audio-LLM family covers LTU-AS~\cite{gong2023ltuas}, Qwen2-Audio~\cite{chu2024qwen2audio}, SALMONN~\cite{tang2024salmonn}, Audio Flamingo 3 and Next~\cite{ghosh2025af3,ghosh2026afnext}, and Qwen3-Omni~\cite{xu2025qwen3omni}, all evaluated zero-shot at their public checkpoints.
We evaluate Sitformer with both 0.8B and 4B responders, zero-shot.
We additionally report Oracle Diarization (oracle speaker segments with model ASR) and Oracle ASR (ground-truth RST) using the same 4B responder.

\textbf{Results and analysis.}
On general conversation comprehension, frontier closed audio-LLMs lead, with Gemini 3.1 Pro at 0.743 and Gemini 3 Flash at 0.670.
Among open systems, Sitformer 4B and Qwen3-Omni both score 0.466, compared with 0.431 for Audio Flamingo Next; scaling the responder from 0.8B to 4B improves this score from 0.306 to 0.466.
Notably, Sitformer (Oracle ASR), which feeds ground-truth RST to the same 4B responder, reaches 0.673 on this axis, narrowing much of the gap to the strongest closed system and pointing to transcription quality as a leading bottleneck for general comprehension.
Oracle diarization raises General comprehension from 0.466 to 0.510, a smaller gain than oracle ASR, suggesting transcription quality is the larger bottleneck in this comparison.

In-the-moment querying tells a different story.
Every competitive system struggles in the 0.30--0.35 range, frontier closed models included, and utterance recall is the consistent weak point (BLEU-1 below 0.2 for nearly every model), reflecting the difficulty of retrieving a precise past utterance among dozens.
Sitformer 4B reaches 0.343 here, comparable to frontier closed models, and is particularly strong on prospective inference (0.601).
Crucially, Sitformer (Oracle ASR) essentially matches its model-RST counterpart and the strongest closed system (0.344) on the aggregate in-the-moment score, despite gains in utterance recall, summarization, and prospective inference.
Identity is the exception to these gains: Oracle-RST underperforms model-RST, and this pattern persists across alternate RST formats and prompts in preliminary experiments.
Two directions emerge: transcription quality is the most direct lever for general comprehension, while in-the-moment querying calls for modeling the situated, partial-context regime in its own right rather than relying on perception alone.

\subsection{Deployment Factors}
\label{subsec:deployment}

Our perceive-then-respond decomposition is deployment-motivated by construction: perception runs continuously over 30s windows and accumulates a compact text RST, so a user query invokes only the lightweight responder, whereas end-to-end audio-LLMs re-encode the entire audio at every query. We profile Sitformer 4B against a representative end-to-end audio-LLM (AF-Next) under a controlled protocol: 40 duration-stratified requests spanning all four test corpora (37--644s audio), batch size 1, temperature 0, BF16 vLLM serving for both LLMs on a single A40 GPU.

As shown in Table~\ref{tab:deployment}, steady-state response is $6.7\times$ faster than AF-Next (0.292 vs. 1.953s mean; $16\times$ faster TTFT), while the cold processing bound, including computation for one perception window, is $2.5\times$ faster.
Thanks to incremental processing and robustness to continuously arriving audio, perception is chunk-streaming at RTF 0.016 ($61\times$ real time), amortized in the background as audio arrives.
Over the profiled duration range, AF-Next's latency grows with conversation duration since it re-encodes the full audio per query, while ours remains stable since the responder reads only the compact RST.
The same compactness bounds memory. Per-request KV is an order of magnitude smaller and stays within 59 MiB even on the longest audio, where AF-Next reaches 898 MiB. No memory growth was detected across sequential perception windows.

\begin{table}[t!]
\centering
\caption{Deployment profile of AF-Next and Sitformer on one A40 GPU}
\label{tab:deployment}
\setlength{\tabcolsep}{4pt}
\setlength{\aboverulesep}{2pt}
\setlength{\belowrulesep}{2pt}
\renewcommand{\arraystretch}{1.0}
\begin{tabular*}{\textwidth}{@{\extracolsep{\fill}}lrrrrccc@{}}
\toprule
\multirow{2}{*}{Methods} \hspace{70pt} & \multicolumn{2}{c}{Latency {\footnotesize (s)}} & \multicolumn{2}{c}{TTFT {\footnotesize (s)}} & \multicolumn{1}{c}{Model load} & \multicolumn{2}{c}{KV {\footnotesize (MiB)}} \\
 & \multicolumn{1}{c}{\footnotesize mean} & \multicolumn{1}{c}{\footnotesize p95} & \multicolumn{1}{c}{\footnotesize mean} & \multicolumn{1}{c}{\footnotesize p95} & \multicolumn{1}{c}{\footnotesize (GiB)} & \multicolumn{1}{c}{\footnotesize mean} & \multicolumn{1}{c}{\footnotesize max} \\
\midrule
AF-Next & 1.953 & 3.402 & 1.732 & 3.238 & 15.5 & 267 & 898 \\
\midrule
Sitformer (perception) & 0.489 & 0.984 & \multicolumn{1}{c}{-} & \multicolumn{1}{c}{-} & 4.0 & \multicolumn{1}{c}{-} & \multicolumn{1}{c}{-} \\
\addlinespace[1pt]
Sitformer (steady state) & 0.292 & 0.819 & 0.106 & 0.163 & 8.6 & 26 & 59 \\
\addlinespace[1pt]
Sitformer (cold bound) & 0.781 & 1.802 & \multicolumn{1}{c}{-} & \multicolumn{1}{c}{-} & \multicolumn{1}{c}{-} & \multicolumn{1}{c}{-} & \multicolumn{1}{c}{-} \\
\bottomrule
\vspace{-15pt}
\end{tabular*}
\end{table}

\section{Conclusion}

We presented Situated Communication Assistance, a problem framing that organizes egocentric multi-party conversational support around three capabilities, \textit{i.e.}, Rich Situated Transcription, general comprehension, and in-the-moment querying.
To address this regime's data deficit, we built SitCom, a corpus exceeding prior multi-party speech datasets by more than an order of magnitude through 15.8k synthesized hours paired with 144 hours of real recordings under a unified RST schema;
SitCom-Bench, a 4.2k-item human-validated benchmark spanning seven comprehension and four in-the-moment subtypes; and Sitformer, a perceive-then-respond baseline that decouples perception from downstream comprehension.
Probing this benchmark surfaces an asymmetry: feeding ground-truth RST to the responder substantially narrows the gap to the strongest closed audio-LLM on general comprehension, yet barely moves in-the-moment performance, identifying the latter as an open challenge that better perception alone cannot resolve. A natural next step is to move from listening alongside the user toward proactively participating in the unfolding group conversation~\cite{hu2025dialoglab,hu2025proactive,chen2025llamapie}, for which SitCom and its benchmark could serve as a foundation.

\begin{ack}
This work was supported by the InnoCORE program of the Ministry of Science and ICT (N10250156),
Institute of Information \& Communications Technology Planning \& Evaluation (IITP) grant funded by the Korea government (MSIT) (No.RS-2019-II191082, No.RS-2025-25442338),
and partly supported by Institute of Information \& Communications Technology Planning \& Evaluation (IITP) grant funded by the Korea government (MSIT) and Korea Evaluation Institute of Industrial Technology (KEIT) grant funded by the Korea government (MOTIE) (No.RS-2026-25524173).
This research was conducted as part of the Sovereign AI Foundation Model Project (Data Track), organized by the Ministry of Science and ICT (MSIT) and supported by the National Information Society Agency (NIA), S.Korea.
\end{ack}

{
    \small
    \bibliographystyle{unsrt}
    \bibliography{main}

\begin{thebibliography}{100}

\bibitem{pichora2016hearing}
M~Kathleen Pichora-Fuller, Sophia~E Kramer, Mark~A Eckert, Brent Edwards,
  Benjamin~WY Hornsby, Larry~E Humes, Ulrike Lemke, Thomas Lunner, Mohan
  Matthen, Carol~L Mackersie, et~al.
\newblock Hearing impairment and cognitive energy: The framework for
  understanding effortful listening (fuel).
\newblock {\em Ear and hearing}, 2016.

\bibitem{peelle2018listening}
Jonathan~E Peelle.
\newblock Listening effort: How the cognitive consequences of acoustic
  challenge are reflected in brain and behavior.
\newblock {\em Ear and hearing}, 2018.

\bibitem{choudhury2021earable}
Romit~Roy Choudhury.
\newblock Earable computing: A new area to think about.
\newblock In {\em HotMobile}, 2021.

\bibitem{hu2025proactive}
Guilin Hu, Malek Itani, Tuochao Chen, and Shyamnath Gollakota.
\newblock Proactive hearing assistants that isolate egocentric conversations.
\newblock In {\em EMNLP}, 2025.

\bibitem{chen2025llamapie}
Tuochao Chen, Nicholas~Scott Batchelder, Alisa Liu, Noah~A Smith, and Shyamnath
  Gollakota.
\newblock Llamapie: Proactive in-ear conversation assistants.
\newblock In {\em ACL Findings}, 2025.

\bibitem{defossez2024moshi}
Alexandre D{\'e}fossez, Laurent Mazar{\'e}, Manu Orsini, Am{\'e}lie Royer,
  Patrick P{\'e}rez, Herv{\'e} J{\'e}gou, Edouard Grave, and Neil Zeghidour.
\newblock Moshi: a speech-text foundation model for real-time dialogue.
\newblock {\em arXiv:2410.00037}, 2024.

\bibitem{nguyen2023dgslm}
Tu~Anh Nguyen, Eugene Kharitonov, Jade Copet, Yossi Adi, Wei-Ning Hsu, Ali
  Elkahky, Paden Tomasello, Robin Algayres, Benoit Sagot, Abdelrahman Mohamed,
  et~al.
\newblock Generative spoken dialogue language modeling.
\newblock {\em TACL}, 2023.

\bibitem{lin2025fdbench1}
Guan-Ting Lin, Jiachen Lian, Tingle Li, Qirui Wang, Gopala Anumanchipalli,
  Alexander~H Liu, and Hung-yi Lee.
\newblock Full-duplex-bench: A benchmark to evaluate full-duplex spoken
  dialogue models on turn-taking capabilities.
\newblock {\em aarXiv:2503.04721}, 2025.

\bibitem{edelsky1981floor}
Carole Edelsky.
\newblock Who's got the floor?
\newblock {\em Language in society}, 1981.

\bibitem{zheng2024bat}
Zhisheng Zheng, Puyuan Peng, Ziyang Ma, Xie Chen, Eunsol Choi, and David
  Harwath.
\newblock Bat: Learning to reason about spatial sounds with large language
  models.
\newblock In {\em ICML}, 2024.

\bibitem{chen2025savvy}
Mingfei Chen, Zijun Cui, Xiulong Liu, Jinlin Xiang, Caleb Zheng, Jingyuan Li,
  and Eli Shlizerman.
\newblock Savvy: Spatial awareness via audio-visual llms through seeing and
  hearing.
\newblock In {\em NeurIPS}, 2025.

\bibitem{kraaij2005ami}
Wessel Kraaij, Thomas Hain, Mike Lincoln, and Wilfried Post.
\newblock The ami meeting corpus.
\newblock In {\em International Conference on Methods and Techniques in
  Behavioral Research}, 2005.

\bibitem{northcutt2020egocom}
Curtis~G Northcutt, Shengxin Zha, Steven Lovegrove, and Richard Newcombe.
\newblock Egocom: A multi-person multi-modal egocentric communications dataset.
\newblock {\em IEEE TPAMI}, 2020.

\bibitem{donley2021easycom}
Jacob Donley, Vladimir Tourbabin, Jung-Suk Lee, Mark Broyles, Hao Jiang, Jie
  Shen, Maja Pantic, Vamsi~Krishna Ithapu, and Ravish Mehra.
\newblock {EasyCom}: An augmented reality dataset to support algorithms for
  easy communication in noisy environments.
\newblock {\em arXiv:2107.04174}, 2021.

\bibitem{godfrey1992switchboard}
John~J Godfrey, Edward~C Holliman, and Jane McDaniel.
\newblock Switchboard: Telephone speech corpus for research and development.
\newblock In {\em ICASSP}, 1992.

\bibitem{cieri2004fisher}
Christopher Cieri, David Miller, and Kevin Walker.
\newblock The fisher corpus: A resource for the next generations of
  speech-to-text.
\newblock In {\em LREC}, 2004.

\bibitem{lee2023dailytalk}
Keon Lee, Kyumin Park, and Daeyoung Kim.
\newblock Dailytalk: Spoken dialogue dataset for conversational text-to-speech.
\newblock In {\em ICASSP}, 2023.

\bibitem{reece2023candor}
Andrew Reece, Gus Cooney, Peter Bull, Christine Chung, Bryn Dawson, Casey
  Fitzpatrick, Tamara Glazer, Dean Knox, Alex Liebscher, and Sebastian Marin.
\newblock The candor corpus: Insights from a large multimodal dataset of
  naturalistic conversation.
\newblock {\em Science advances}, 2023.

\bibitem{lin2024styletalk}
Guan-Ting Lin, Cheng-Han Chiang, and Hung-yi Lee.
\newblock Advancing large language models to capture varied speaking styles and
  respond properly in spoken conversations.
\newblock In {\em ACL}, 2024.

\bibitem{lee2025behaviorsd}
Sehun Lee, Kang-wook Kim, and Gunhee Kim.
\newblock Behavior-sd: Behaviorally aware spoken dialogue generation with large
  language models.
\newblock In {\em NAACL}, 2025.

\bibitem{vinciarelli2009canal9}
Alessandro Vinciarelli, Alfred Dielmann, Sarah Favre, and Hugues Salamin.
\newblock Canal9: A database of political debates for analysis of social
  interactions.
\newblock In {\em International Conference on Affective Computing and
  Intelligent Interaction and Workshops}, 2009.

\bibitem{hung2010idiap}
Hayley Hung and Gokul Chittaranjan.
\newblock The idiap wolf corpus: exploring group behaviour in a competitive
  role-playing game.
\newblock In {\em ACM MM}, 2010.

\bibitem{poria2019meld}
Soujanya Poria, Devamanyu Hazarika, Navonil Majumder, Gautam Naik, Erik
  Cambria, and Rada Mihalcea.
\newblock Meld: A multimodal multi-party dataset for emotion recognition in
  conversations.
\newblock In {\em ACL}, 2019.

\bibitem{vinnikov2024notsofar}
Alon Vinnikov, Amir~Ivry Mark, Aviv Hurvitz, Igor Abramovski, Sharon Koubi,
  Ilya Gurvich, Shai Peer, Xiong Xiao, Benjamin Elizalde, Naoyuki Kanda, et~al.
\newblock Notsofar-1 challenge: New datasets, baseline, and tasks for distant
  meeting transcription.
\newblock In {\em Proceedings of CHiME}, 2024.

\bibitem{lowe2015ubuntu}
Ryan Lowe, Nissan Pow, Iulian~Vlad Serban, and Joelle Pineau.
\newblock The ubuntu dialogue corpus: A large dataset for research in
  unstructured multi-turn dialogue systems.
\newblock In {\em SIGDIAL}, 2015.

\bibitem{ouchi2016addressee}
Hiroki Ouchi and Yuta Tsuboi.
\newblock Addressee and response selection for multi-party conversation.
\newblock In {\em EMNLP}, 2016.

\bibitem{kummerfeld2019large}
Jonathan~K Kummerfeld, Sai~R Gouravajhala, Joseph~J Peper, Vignesh Athreya,
  Chulaka Gunasekara, Jatin Ganhotra, Siva~Sankalp Patel, Lazaros~C
  Polymenakos, and Walter Lasecki.
\newblock A large-scale corpus for conversation disentanglement.
\newblock In {\em ACL}, 2019.

\bibitem{yang2019friendsqa}
Zhengzhe Yang and Jinho~D Choi.
\newblock Friendsqa: Open-domain question answering on tv show transcripts.
\newblock In {\em SIGDIAL}, 2019.

\bibitem{li2020molweni}
Jiaqi Li, Ming Liu, Min-Yen Kan, Zihao Zheng, Zekun Wang, Wenqiang Lei, Ting
  Liu, and Bing Qin.
\newblock Molweni: A challenge multiparty dialogues-based machine reading
  comprehension dataset with discourse structure.
\newblock In {\em COLING}, 2020.

\bibitem{wu2022qaconv}
Chien-Sheng Wu, Andrea Madotto, Wenhao Liu, Pascale Fung, and Caiming Xiong.
\newblock Qaconv: Question answering on informative conversations.
\newblock In {\em ACL}, 2022.

\bibitem{prasad2023meetingqa}
Archiki Prasad, Trung Bui, Seunghyun Yoon, Hanieh Deilamsalehy, Franck
  Dernoncourt, and Mohit Bansal.
\newblock Meetingqa: Extractive question-answering on meeting transcripts.
\newblock In {\em ACL}, 2023.

\bibitem{hu2019gsn}
Wenpeng Hu, Zhangming Chan, Bing Liu, Dongyan Zhao, Jinwen Ma, and Rui Yan.
\newblock Gsn: A graph-structured network for multi-party dialogues.
\newblock In {\em IJCAI}, 2019.

\bibitem{gu2021mpcbert}
Jia-Chen Gu, Chongyang Tao, Zhenhua Ling, Can Xu, Xiubo Geng, and Daxin Jiang.
\newblock Mpc-bert: A pre-trained language model for multi-party conversation
  understanding.
\newblock In {\em ACL}, 2021.

\bibitem{gu2022hetermpc}
Jia-Chen Gu, Chao-Hong Tan, Chongyang Tao, Zhen-Hua Ling, Huang Hu, Xiubo Geng,
  and Daxin Jiang.
\newblock Hetermpc: A heterogeneous graph neural network for response
  generation in multi-party conversations.
\newblock In {\em ACL}, 2022.

\bibitem{li2023em}
Yiyang Li and Hai Zhao.
\newblock Em pre-training for multi-party dialogue response generation.
\newblock In {\em ACL}, 2023.

\bibitem{tan2023chatgpt}
Chao-Hong Tan, Jia-Chen Gu, and Zhen-Hua Ling.
\newblock Is chatgpt a good multi-party conversation solver?
\newblock In {\em EMNLP Findings}, 2023.

\bibitem{penzo2024llms}
Nicol{\`o} Penzo, Maryam Sajedinia, Bruno Lepri, Sara Tonelli, and Marco
  Guerini.
\newblock Do llms suffer from multi-party hangover? a diagnostic approach to
  addressee recognition and response selection in conversations.
\newblock In {\em EMNLP}, 2024.

\bibitem{mao2024muca}
Manqing Mao, Paishun Ting, Yijian Xiang, Mingyang Xu, Julia Chen, and Jianzhe
  Lin.
\newblock Multi-user chat assistant (muca): a framework using llms to
  facilitate group conversations.
\newblock {\em arXiv:2401.04883}, 2024.

\bibitem{gu2022says}
Jia-Chen Gu, Chongyang Tao, and Zhen-Hua Ling.
\newblock Who says what to whom: A survey of multi-party conversations.
\newblock In {\em IJCAI}, 2022.

\bibitem{aoki2006party}
Paul~M Aoki, Margaret~H Szymanski, Luke Plurkowski, James~D Thornton, Allison
  Woodruff, and Weilie Yi.
\newblock Where's the" party" in" multi-party"? analyzing the structure of
  small-group sociable talk.
\newblock In {\em CSCW}, 2006.

\bibitem{lee2018spokensquad}
Chia-Hsuan Lee, Szu-Lin Wu, Chi-Liang Liu, and Hung-yi Lee.
\newblock Spoken squad: A study of mitigating the impact of speech recognition
  errors on listening comprehension.
\newblock In {\em Interspeech}, 2018.

\bibitem{lee2018odsqa}
Chia-Hsuan Lee, Shang-Ming Wang, Huan-Cheng Chang, and Hung-Yi Lee.
\newblock Odsqa: Open-domain spoken question answering dataset.
\newblock In {\em IEEE SLT}, 2018.

\bibitem{zhang2023speechgpt}
Dong Zhang, Shimin Li, Xin Zhang, Jun Zhan, Pengyu Wang, Yaqian Zhou, and
  Xipeng Qiu.
\newblock Speechgpt: Empowering large language models with intrinsic
  cross-modal conversational abilities.
\newblock In {\em EMNLP Findings}, 2023.

\bibitem{chu2024qwen2audio}
Yunfei Chu, Jin Xu, Qian Yang, Haojie Wei, Xipin Wei, Zhifang Guo, Yichong
  Leng, Yuanjun Lv, Jinzheng He, Junyang Lin, et~al.
\newblock Qwen2-audio technical report.
\newblock {\em arXiv:2407.10759}, 2024.

\bibitem{tang2024salmonn}
Changli Tang, Wenyi Yu, Guangzhi Sun, Xianzhao Chen, Tian Tan, Wei Li, Lu~Lu,
  Zejun MA, and Chao Zhang.
\newblock Salmonn: Towards generic hearing abilities for large language models.
\newblock In {\em ICLR}, 2024.

\bibitem{fang2025llamaomni}
Qingkai Fang, Shoutao Guo, Yan Zhou, Zhengrui Ma, Shaolei Zhang, and Yang Feng.
\newblock Llama-omni: Seamless speech interaction with large language models.
\newblock In {\em ICLR}, 2025.

\bibitem{chen2025orise}
Chen Chen, Ke~Hu, Chao-Han~Huck Yang, Ankita Pasad, Edresson Casanova, Weiqing
  Wang, Szu-Wei Fu, Jason Li, Zhehuai Chen, Jagadeesh Balam, et~al.
\newblock Reinforcement learning enhanced full-duplex spoken dialogue language
  models for conversational interactions.
\newblock In {\em COLM}, 2025.

\bibitem{yu2025salmonnomni}
Wenyi Yu, Siyin Wang, Xiaoyu Yang, Xianzhao Chen, Xiaohai Tian, Jun Zhang,
  Guangzhi Sun, Lu~Lu, Yuxuan Wang, and Chao Zhang.
\newblock Salmonn-omni: A standalone speech llm without codec injection for
  full-duplex conversation.
\newblock In {\em NeurIPS}, 2025.

\bibitem{qian2025covomix2}
Yao Qian, Xiaofei Wang, Manthan Thakker, Dongmei Wang, Jianwei Yu, Haibin Wu,
  Yuxuan Hu, Jinyu Li, Yanmin Qian, et~al.
\newblock Covomix2: Advancing zero-shot dialogue generation with fully
  non-autoregressive flow matching.
\newblock In {\em NeurIPS}, 2025.

\bibitem{lin2026fdbench15}
Guan-Ting Lin, Shih-Yun~Shan Kuan, Qirui Wang, Jiachen Lian, Tingle Li, Shinji
  Watanabe, and Hung-yi Lee.
\newblock Full-duplex-bench v1. 5: Evaluating overlap handling for full-duplex
  speech models.
\newblock In {\em ICASSP}, 2026.

\bibitem{arora2025talkingturns}
Siddhant Arora, Zhiyun Lu, Chung-Cheng Chiu, Ruoming Pang, and Shinji Watanabe.
\newblock Talking turns: Benchmarking audio foundation models on turn-taking
  dynamics.
\newblock In {\em ICLR}, 2025.

\bibitem{sacks1974simplest}
Harvey Sacks, Emanuel~A Schegloff, and Gail Jefferson.
\newblock A simplest systematics for the organization of turn-taking for
  conversation.
\newblock {\em Language}, 1974.

\bibitem{wang2025msubench}
Shuai Wang, Zhaokai Sun, Zhennan Lin, Chengyou Wang, Zhou Pan, and Lei Xie.
\newblock Msu-bench: Towards understanding the conversational multi-talker
  scenarios.
\newblock {\em arXiv:2508.08155}, 2025.

\bibitem{kwon2026m3slu}
Yejin Kwon, Taewoo Kang, Hyunsoo Yoon, and Changouk Kim.
\newblock M3-slu: Evaluating speaker-attributed reasoning in multimodal large
  language models.
\newblock In {\em LREC}, 2026.

\bibitem{xie2025thinking}
Jiamin Xie, Ju~Lin, Yiteng Huang, Tyler Vuong, Zhaojiang Lin, Zhaojun Yang,
  Peng Su, Prashant Rawat, Sangeeta Srivastava, Ming Sun, et~al.
\newblock Thinking in directivity: Speech large language model for multi-talker
  directional speech recognition.
\newblock In {\em Interspeech}, pages 3898--3902, 2025.

\bibitem{chen2022soundspaces2}
Changan Chen, Carl Schissler, Sanchit Garg, Philip Kobernik, Alexander Clegg,
  Paul Calamia, Dhruv Batra, Philip Robinson, and Kristen Grauman.
\newblock Soundspaces 2.0: A simulation platform for visual-acoustic learning.
\newblock In {\em NeurIPS}, 2022.

\bibitem{devnani2024elsa}
Bhavika Devnani, Skyler Seto, Zakaria Aldeneh, Alessandro Toso, Elena
  Menyaylenko, Barry-John Theobald, Jonathan Sheaffer, and Miguel Sarabia.
\newblock Learning spatially-aware language and audio embeddings.
\newblock In {\em NeurIPS}, 2024.

\bibitem{tang2024canllm}
Changli Tang, Wenyi Yu, Guangzhi Sun, Xianzhao Chen, Tian Tan, Wei Li, Jun
  Zhang, Lu~Lu, Zejun Ma, Yuxuan Wang, et~al.
\newblock Can large language models understand spatial audio?
\newblock In {\em Interspeech}, 2024.

\bibitem{jiang2022egocentric}
Hao Jiang, Calvin Murdock, and Vamsi~Krishna Ithapu.
\newblock Egocentric deep multi-channel audio-visual active speaker
  localization.
\newblock In {\em CVPR}, 2022.

\bibitem{ryan2023egocentric}
Fiona Ryan, Hao Jiang, Abhinav Shukla, James~M Rehg, and Vamsi~Krishna Ithapu.
\newblock Egocentric auditory attention localization in conversations.
\newblock In {\em CVPR}, 2023.

\bibitem{yun2024swl}
Heeseung Yun, Ruohan Gao, Ishwarya Ananthabhotla, Anurag Kumar, Jacob Donley,
  Chao Li, Gunhee Kim, Vamsi~Krishna Ithapu, and Calvin Murdock.
\newblock Spherical world-locking for audio-visual localization in egocentric
  videos.
\newblock In {\em ECCV}, 2024.

\bibitem{chowdhury2025egoadapt}
Sanjoy Chowdhury, Subrata Biswas, Sayan Nag, Tushar Nagarajan, Calvin Murdock,
  Ishwarya Ananthabhotla, Yijun Qian, Vamsi~Krishna Ithapu, Dinesh Manocha, and
  Ruohan Gao.
\newblock Egoadapt: Adaptive multisensory distillation and policy learning for
  efficient egocentric perception.
\newblock In {\em ICCV}, 2025.

\bibitem{sarabia2023spatiallibri}
Miguel Sarabia, Elena Menyaylenko, Alessandro Toso, Skyler Seto, Zakaria
  Aldeneh, Shadi Pirhosseinloo, Luca Zappella, Barry-John Theobald, Nicholas
  Apostoloff, and Jonathan Sheaffer.
\newblock Spatial librispeech: An augmented dataset for spatial audio learning.
\newblock In {\em Interspeech}, 2023.

\bibitem{grauman2022ego4d}
Kristen Grauman, Andrew Westbury, Eugene Byrne, Zachary Chavis, Antonino
  Furnari, Rohit Girdhar, Jackson Hamburger, Hao Jiang, Miao Liu, Xingyu Liu,
  et~al.
\newblock Ego4d: Around the world in 3,000 hours of egocentric video.
\newblock In {\em CVPR}, 2022.

\bibitem{vzmolikova2024chime8}
Kate{\v{r}}ina {\v{Z}}mol{\'\i}kov{\'a}, Simone Merello, Kaustubh Kalgaonkar,
  Ju~Lin, Niko Moritz, Pingchuan Ma, Ming Sun, Honglie Chen, Antoine Saliou,
  Stavros Petridis, et~al.
\newblock The chime-8 mmcsg challenge: Multi-modal conversations in smart
  glasses.
\newblock In {\em Proceedings of CHiME}, 2024.

\bibitem{park2022review}
Tae~Jin Park, Naoyuki Kanda, Dimitrios Dimitriadis, Kyu~J Han, Shinji Watanabe,
  and Shrikanth Narayanan.
\newblock A review of speaker diarization: Recent advances with deep learning.
\newblock {\em Computer Speech \& Language}, 2022.

\bibitem{bredin2023pyannote}
Herv{\'e} Bredin.
\newblock pyannote. audio 2.1 speaker diarization pipeline: principle,
  benchmark, and recipe.
\newblock In {\em Interspeech}, 2023.

\bibitem{park2025sortformer}
Taejin Park, Ivan Medennikov, Kunal Dhawan, Weiqing Wang, He~Huang, Nithin~Rao
  Koluguri, Krishna~C Puvvada, Jagadeesh Balam, and Boris Ginsburg.
\newblock Sortformer: A novel approach for permutation-resolved speaker
  supervision in speech-to-text systems.
\newblock In {\em ICML}, 2025.

\bibitem{hinton2012deep}
Geoffrey Hinton, Li~Deng, Dong Yu, George~E Dahl, Abdel-rahman Mohamed, Navdeep
  Jaitly, Andrew Senior, Vincent Vanhoucke, Patrick Nguyen, Tara~N Sainath,
  et~al.
\newblock Deep neural networks for acoustic modeling in speech recognition: The
  shared views of four research groups.
\newblock {\em IEEE Signal processing magazine}, 2012.

\bibitem{gulati2020conformer}
Anmol Gulati, James Qin, Chung-Cheng Chiu, Niki Parmar, Yu~Zhang, Jiahui Yu,
  Wei Han, Shibo Wang, Zhengdong Zhang, Yonghui Wu, et~al.
\newblock Conformer: Convolution-augmented transformer for speech recognition.
\newblock In {\em Interspeech}, 2020.

\bibitem{radford2023robust}
Alec Radford, Jong~Wook Kim, Tao Xu, Greg Brockman, Christine McLeavey, and
  Ilya Sutskever.
\newblock Robust speech recognition via large-scale weak supervision.
\newblock In {\em ICML}, 2023.

\bibitem{fiscus2006rich}
Jonathan~G Fiscus, Jerome Ajot, Martial Michel, and John~S Garofolo.
\newblock The rich transcription 2006 spring meeting recognition evaluation.
\newblock In {\em International Workshop on Machine Learning for Multimodal
  Interaction}, 2006.

\bibitem{shafey2019joint}
Laurent~El Shafey, Hagen Soltau, and Izhak Shafran.
\newblock Joint speech recognition and speaker diarization via sequence
  transduction.
\newblock In {\em Interspeech}, 2019.

\bibitem{lopez2019keyword}
Ivan Lopez-Espejo, Zheng-Hua Tan, and Jesper Jensen.
\newblock Keyword spotting for hearing assistive devices robust to external
  speakers.
\newblock In {\em Interspeech}, 2019.

\bibitem{bronkhorst1988effect}
AW~Bronkhorst and R~Plomp.
\newblock The effect of head-induced interaural time and level differences on
  speech intelligibility in noise.
\newblock {\em The Journal of the Acoustical Society of America}, 1988.

\bibitem{bronkhorst2015cocktail}
Adelbert~W Bronkhorst.
\newblock The cocktail-party problem revisited: early processing and selection
  of multi-talker speech.
\newblock {\em Attention, Perception, \& Psychophysics}, 2015.

\bibitem{chakrabarty2019multi}
Soumitro Chakrabarty and Emanu{\"e}l~AP Habets.
\newblock Multi-speaker doa estimation using deep convolutional networks
  trained with noise signals.
\newblock {\em IEEE Journal of Selected Topics in Signal Processing}, 2019.

\bibitem{he2021neural}
Weipeng He, Petr Motlicek, and Jean-Marc Odobez.
\newblock Neural network adaptation and data augmentation for multi-speaker
  direction-of-arrival estimation.
\newblock {\em IEEE TASLP}, 2021.

\bibitem{yang2024airbench}
Qian Yang, Jin Xu, Wenrui Liu, Yunfei Chu, Ziyue Jiang, Xiaohuan Zhou, Yichong
  Leng, Yuanjun Lv, Zhou Zhao, Chang Zhou, et~al.
\newblock Air-bench: Benchmarking large audio-language models via generative
  comprehension.
\newblock In {\em ACL}, 2024.

\bibitem{sakshi2025mmau}
S~Sakshi, Utkarsh Tyagi, Sonal Kumar, Ashish Seth, Ramaneswaran Selvakumar,
  Oriol Nieto, Ramani Duraiswami, Sreyan Ghosh, and Dinesh Manocha.
\newblock Mmau: A massive multi-task audio understanding and reasoning
  benchmark.
\newblock In {\em ICLR}, 2025.

\bibitem{yang2025svbench}
Zhenyu Yang, Yuhang Hu, Zemin Du, Dizhan Xue, Shengsheng Qian, Jiahong Wu, Fan
  Yang, Weiming Dong, and Changsheng Xu.
\newblock Svbench: A benchmark with temporal multi-turn dialogues for streaming
  video understanding.
\newblock In {\em ICLR}, 2025.

\bibitem{lin2026streamingbench}
Junming Lin, Zheng Fang, Chi Chen, Haoxuan Cheng, Zihao Wan, Fuwen Luo, Ziyue
  Wang, Peng Li, Yang Liu, and Maosong Sun.
\newblock Streamingbench: Assessing the gap for mllms to achieve streaming
  video understanding.
\newblock In {\em ICASSP}, 2026.

\bibitem{medennikov2025streaming}
Ivan Medennikov, Taejin Park, Weiqing Wang, He~Huang, Kunal Dhawan, Jinhan
  Wang, Jagadeesh Balam, and Boris Ginsburg.
\newblock Streaming sortformer: Speaker cache-based online speaker diarization
  with arrival-time ordering.
\newblock In {\em Interspeech}, 2025.

\bibitem{egbert1997schisming}
Maria~M Egbert.
\newblock Schisming: The collaborative transformation from a single
  conversation to multiple conversations.
\newblock {\em Research on Language and Social Interaction}, 1997.

\bibitem{kim2023soda}
Hyunwoo Kim, Jack Hessel, Liwei Jiang, Peter West, Ximing Lu, Youngjae Yu, Pei
  Zhou, Ronan Bras, Malihe Alikhani, Gunhee Kim, et~al.
\newblock Soda: Million-scale dialogue distillation with social commonsense
  contextualization.
\newblock In {\em EMNLP}, 2023.

\bibitem{dunbar1995size}
Robin~IM Dunbar, Neill~DC Duncan, and Daniel Nettle.
\newblock Size and structure of freely forming conversational groups.
\newblock {\em Human nature}, 1995.

\bibitem{meyer2025nemotronpersonas}
Yev Meyer and Dane Corneil.
\newblock {Nemotron-Personas-USA}: Synthetic personas aligned to real-world
  distributions.
\newblock https://huggingface.co/datasets/nvidia/Nemotron-Personas-USA, 2025.

\bibitem{otoearth2025otospeech}
otoearth.
\newblock otospeech-full-duplex-280h: Full-duplex conversational speech
  dataset.
\newblock
  \url{https://huggingface.co/datasets/otoearth/otoSpeech-full-duplex-280h},
  2025.

\bibitem{zen2019libritts}
Heiga Zen, Viet Dang, Rob Clark, Yu~Zhang, Ron~J Weiss, Ye~Jia, Zhifeng Chen,
  and Yonghui Wu.
\newblock Libritts: A corpus derived from librispeech for text-to-speech.
\newblock In {\em Interspeech}, 2019.

\bibitem{strauss2010proactive}
Petra-Maria Strauss and Wolfgang Minker.
\newblock {\em Proactive spoken dialogue interaction in multi-party
  environments}.
\newblock Springer, 2010.

\bibitem{zhu2026omnivoice}
Han Zhu, Lingxuan Ye, Wei Kang, Zengwei Yao, Liyong Guo, Fangjun Kuang, Zhifeng
  Han, Weiji Zhuang, Long Lin, and Daniel Povey.
\newblock Omnivoice: Towards omnilingual zero-shot text-to-speech with
  diffusion language models.
\newblock {\em arXiv:2604.00688}, 2026.

\bibitem{inoue2024maai}
Koji Inoue, Bing'er Jiang, Erik Ekstedt, Tatsuya Kawahara, and Gabriel Skantze.
\newblock Real-time and continuous turn-taking prediction using voice activity
  projection.
\newblock In {\em International Workshop on Spoken Dialogue Systems
  Technology}, 2024.

\bibitem{inoue2025maaibackchannel}
Koji Inoue, Divesh Lala, Gabriel Skantze, and Tatsuya Kawahara.
\newblock Yeah, un, oh: Continuous and real-time backchannel prediction with
  fine-tuning of voice activity projection.
\newblock In {\em NAACL}, 2025.

\bibitem{mccarthy2010mtld}
Philip~M McCarthy and Scott Jarvis.
\newblock Mtld, vocd-d, and hd-d: A validation study of sophisticated
  approaches to lexical diversity assessment.
\newblock {\em Behavior research methods}, 2010.

\bibitem{reimers2019sentence}
Nils Reimers and Iryna Gurevych.
\newblock Sentence-bert: Sentence embeddings using siamese bert-networks.
\newblock In {\em EMNLP}, 2019.

\bibitem{tevet2021evaluating}
Guy Tevet and Jonathan Berant.
\newblock Evaluating the evaluation of diversity in natural language
  generation.
\newblock In {\em EACL}, 2021.

\bibitem{ding2023enhancing}
Ning Ding, Yulin Chen, Bokai Xu, Yujia Qin, Shengding Hu, Zhiyuan Liu, Maosong
  Sun, and Bowen Zhou.
\newblock Enhancing chat language models by scaling high-quality instructional
  conversations.
\newblock In {\em EMNLP}, 2023.

\bibitem{iab2024contenttaxonomy}
{Interactive Advertising Bureau}.
\newblock {IAB} content taxonomy 3.1, 2024.

\bibitem{chang2017matterport3d}
Angel Chang, Angela Dai, Thomas Funkhouser, Maciej Halber, Matthias Niebner,
  Manolis Savva, Shuran Song, Andy Zeng, and Yinda Zhang.
\newblock Matterport3d: Learning from rgb-d data in indoor environments.
\newblock In {\em 3DV}, 2017.

\bibitem{li2025sonicsim}
Kai Li, Wendi Sang, Chang Zeng, Runxuan Yang, Guo Chen, and Xiaolin Hu.
\newblock Sonicsim: A customizable simulation platform for speech processing in
  moving sound source scenarios.
\newblock In {\em ICLR}, 2025.

\bibitem{leishman2021directivity}
Timothy~W Leishman, Samuel~D Bellows, Claire~M Pincock, and Jennifer~K Whiting.
\newblock High-resolution spherical directivity of live speech from a
  multiple-capture transfer function method.
\newblock {\em The Journal of the Acoustical Society of America}, 2021.

\bibitem{itu1996hats}
P~ITU.
\newblock 58: Head and torso simulator for telephonometry.
\newblock {\em Approved August}, 1996.

\bibitem{mesaros2016tutscene}
Annamaria Mesaros, Toni Heittola, and Tuomas Virtanen.
\newblock Tut database for acoustic scene classification and sound event
  detection.
\newblock In {\em 2016 24th European signal processing conference}, 2016.

\bibitem{snyder2015musan}
David Snyder, Guoguo Chen, and Daniel Povey.
\newblock Musan: A music, speech, and noise corpus.
\newblock {\em arXiv preprint arXiv:1510.08484}, 2015.

\bibitem{jefferson1989preliminary}
Gail Jefferson.
\newblock Preliminary notes on a possible metric which provides for a'standard
  maximum'silence of approximately one second in conversation.
\newblock {\em Conversation: An Interdisciplinary Perspective}, 1989.

\bibitem{campione2002large}
Estelle Campione, Jean V{\'e}ronis, et~al.
\newblock A large-scale multilingual study of silent pause duration.
\newblock In {\em Speech prosody}, 2002.

\bibitem{heldner2010pauses}
Mattias Heldner and Jens Edlund.
\newblock Pauses, gaps and overlaps in conversations.
\newblock {\em Journal of Phonetics}, 2010.

\bibitem{levinson2015timing}
Stephen~C Levinson and Francisco Torreira.
\newblock Timing in turn-taking and its implications for processing models of
  language.
\newblock {\em Frontiers in psychology}, 2015.

\bibitem{brandner2020pilot}
Manuel Brandner, Remi Blandin, Matthias Frank, and Alois Sontacchi.
\newblock A pilot study on the influence of mouth configuration and torso on
  singing voice directivity.
\newblock {\em The Journal of the Acoustical Society of America}, 2020.

\bibitem{hirvonen2015classification}
Toni Hirvonen.
\newblock Classification of spatial audio location and content using
  convolutional neural networks.
\newblock In {\em Audio Engineering Society Convention}, 2015.

\bibitem{hammer2021dynamically}
Hodaya Hammer, Shlomo~E Chazan, Jacob Goldberger, and Sharon Gannot.
\newblock Dynamically localizing multiple speakers based on the time-frequency
  domain.
\newblock {\em EURASIP Journal on Audio, Speech, and Music Processing}, 2021.

\bibitem{wang2025speaker}
Weiqing Wang, Taejin Park, Ivan Medennikov, Jinhan Wang, Kunal Dhawan,
  He~Huang, Nithin~Rao Koluguri, Jagadeesh Balam, and Boris Ginsburg.
\newblock Speaker targeting via self-speaker adaptation for multi-talker asr.
\newblock {\em Interspeech}, 2025.

\bibitem{qwen35}
{Qwen Team}.
\newblock {Qwen3.5}: Towards native multimodal agents, February 2026.

\bibitem{ghosh2026afnext}
Sreyan Ghosh, Arushi Goel, Kaousheik Jayakumar, Lasha Koroshinadze, Nishit
  Anand, Zhifeng Kong, Siddharth Gururani, Sang-gil Lee, Jaehyeon Kim, Aya
  Aljafari, et~al.
\newblock Audio flamingo next: Next-generation open audio-language models for
  speech, sound, and music.
\newblock {\em arXiv:2604.10905}, 2026.

\bibitem{peng2026vibevoice}
Zhiliang Peng, Jianwei Yu, Yaoyao Chang, Zilong Wang, Li~Dong, Yingbo Hao,
  Yujie Tu, Chenyu Yang, Wenhui Wang, Songchen Xu, et~al.
\newblock Vibevoice-asr technical report.
\newblock {\em arXiv:2601.18184}, 2026.

\bibitem{gong2023ltuas}
Yuan Gong, Alexander~H Liu, Hongyin Luo, Leonid Karlinsky, and James Glass.
\newblock Joint audio and speech understanding.
\newblock In {\em ASRU}, 2023.

\bibitem{ghosh2025af3}
Sreyan Ghosh, Arushi Goel, Jaehyeon Kim, Sonal Kumar, Zhifeng Kong, Sang-gil
  Lee, Chao-Han~Huck Yang, Ramani Duraiswami, Dinesh Manocha, Rafael Valle,
  et~al.
\newblock Audio flamingo 3: Advancing audio intelligence with fully open large
  audio language models.
\newblock In {\em NeurIPS}, 2025.

\bibitem{xu2025qwen3omni}
Jin Xu, Zhifang Guo, Hangrui Hu, Yunfei Chu, Xiong Wang, Jinzheng He, Yuxuan
  Wang, Xian Shi, Ting He, Xinfa Zhu, et~al.
\newblock Qwen3-omni technical report.
\newblock {\em arXiv:2509.17765}, 2025.

\bibitem{hu2025dialoglab}
Erzhen Hu, Yanhe Chen, Mingyi Li, Vrushank Phadnis, Pingmei Xu, Xun Qian, Alex
  Olwal, David Kim, Seongkook Heo, and Ruofei Du.
\newblock Dialoglab: Authoring, simulating, and testing dynamic human-ai group
  conversations.
\newblock In {\em UIST}, 2025.

\end{thebibliography}
}

\end{document}